\documentclass[letterpaper,twocolumn,10pt]{article}
\usepackage{usenix2019_v3}
\usepackage{pervasives}

\usepackage{tikz}

\usepackage{comment}

\usepackage{xcolor}

\usepackage{algorithm}
\usepackage{amsmath}
\usepackage{amsfonts}

\usepackage{algpseudocode}
\usepackage{algorithmicx}

\usepackage{nicefrac}

\usepackage[capitalize]{cleveref} 

\usepackage{enumitem}
\setlist{topsep=1pt, partopsep=0pt, itemsep=1pt, parsep=1pt, leftmargin=10pt}
\usepackage{xspace}
\usepackage{enumitem}

\usepackage{tcolorbox}

\usepackage{multicol}
\usepackage{multirow}
\usepackage{makecell}
\usepackage{booktabs}

\usepackage{siunitx}

\definecolor{olivegreen}{rgb}{0, 0.6, 0}
\definecolor{redorange}{HTML}{FF5349}
\definecolor{blue(ncs)}{rgb}{0.0, 0.53, 0.74}
\definecolor{navy}{HTML}{273BE2}

\definecolor{black}{HTML}{000000}
\definecolor{white}{HTML}{ffffff}
\definecolor{color1}{HTML}{ACE5EE}
\definecolor{color2}{HTML}{0093AF}
\definecolor{color3}{HTML}{CC0000}
\definecolor{color4}{HTML}{0087BD}
\definecolor{color5}{HTML}{333399}
\definecolor{color6}{HTML}{20B2AA}

\usepackage{colortbl} 

\usepackage{pifont}

\usepackage{xurl}

\newcommand{\SY}[1]{{\color{blue}[\textbf{\sc SPark}: \textit{#1}]}}

\iffalse 
\renewcommand{\SY}[1]{}
\else
\fi

\usepackage{tikz}

\begin{document}

\date{}

\title{Batch-Invariant LLM Serving by Fixing the Reduction Order in GPU Kernels}

\author{
{\rm Seongyeon Park\thanks{Work done during an internship at Microsoft Research.}}\\
Seoul National University
\and
{\rm Sebastian Burckhardt}\\
Microsoft Research
\and
{\rm Tyler Sorensen}\\
Microsoft Research
\and
{\rm Jinho Lee}\\
Seoul National University
\and
{\rm Abhinav Jangda}\\
 Microsoft Research
}

\maketitle

\begin{abstract}
Large language model (LLM) inference serving systems adapt GPU kernels to batch size for performance.
These choices can change floating-point reduction orders, causing identical prompts to produce different outputs across batch sizes and positions.
This batch variance undermines reproducibility and stability during both inference and training.
In this paper, we present \sysname{}, a system that ensures \emph{batch invariance} when serving an LLM, i.e., the same outputs for the same input prompts irrespective of the batch size.
While existing systems achieve batch invariance by sacrificing performance, \sysname{} ensures batch invariance with only small overheads over batch-variant state-of-the-art serving systems.

\sysname{} achieves batch invariance by fixing numerical reduction orders while retaining fast GPU kernel execution.
It has an offline phase that selects the maximum number of reduction splits from small batch sizes and runtime kernels that use this maximum split count for higher batch sizes, thus ensuring the same reduction order for all batch sizes.
It provides efficient batch-invariant kernels for three important operations: Generalized Matrix Multiplication, Attention, and AllReduce, which collectively account for most of the end-to-end execution time.
In our evaluation on NVIDIA H200 GPUs and Qwen3 models, \sysname{} produced bitwise-identical token outputs across all evaluated batch sizes while retaining at least 89\% of vLLM's inference throughput.
In an \texttt{fp8} reinforcement-learning post-training scenario, \sysname{} ensures that there are no mismatches between training and rollout inference, achieving quality comparable to \texttt{bf16} with 3\% faster training.

\end{abstract}

\section{Introduction}
\label{sec:introduction}

Advances in the capabilities of large language models (LLMs) have led to significant progress in several fields of science and technology.
It has long been recognized that LLMs can generate different outputs for the same input prompt, but addressing this issue efficiently remains challenging~\cite{vllmbi,llm422026,thinkingmachines2025}.
Apart from inference, this inconsistency has been shown to be a problem for training scenarios~\cite{mai-rl-report}.
Thus, an LLM engine that provides consistent outputs can improve both the user experience and LLM training.
A major source of this inconsistency is the non-associativity of floating-point additions within an LLM layer, where a small error in each layer can be amplified, resulting in a different output token.
Moreover, the lower precision of quantized floating-point formats, like \texttt{fp8} and \texttt{fp4}, increases the error due to non-associativity compared with higher-precision floating-point formats.
For example, each LLM layer multiplies the input matrix by its weights and executing it with different parallel algorithms can generate different results.


\begin{figure*}[t]
    \centering
    \begin{subfigure}[b]{0.63\textwidth}
        \centering
        \includegraphics[width=\linewidth]{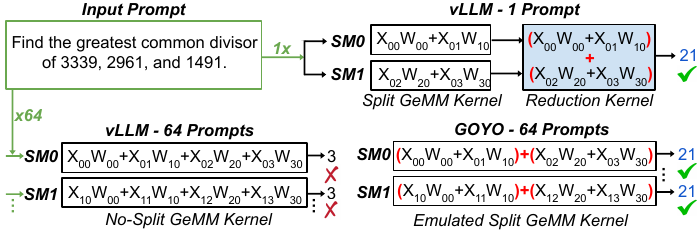}
        \caption{Outputs for the same prompt replicated in batches of size 1 or 64 for vLLM and \sysname{}.}
        \label{fig:intro:example}
    \end{subfigure}
    \hfill
    \begin{subfigure}[b]{0.35\textwidth}
        \includegraphics[width=\columnwidth]{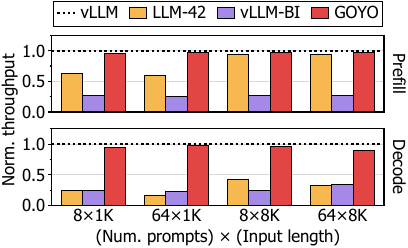}
        \vspace{-5mm}
        \caption{Normalized end-to-end throughput.}
        \label{fig:intro:eval}
    \end{subfigure}
    \caption{
    Overview of batch variance and \sysname{} on Qwen3-32B (\texttt{bf16}, TP4 on NVIDIA H200 GPUs).
    (a) Replicating the same prompt across batch sizes (1 vs.\ 64) changes vLLM's GeMM reduction order and alters the generated answer, whereas \sysname{} emulates the small-batch split reduction to produce identical outputs.
    (b) Unlike existing batch-invariant systems (LLM-42 and vLLM-BI), \sysname{} achieves batch invariance with negligible throughput overhead over vLLM.
}
    \label{fig:intro}
\end{figure*}

A Generalized Matrix Multiplication (GeMM) operation takes an input $X$ of shape $[M, K]$ and a weight matrix $W$ of shape $[K, N]$, with scalars $\alpha$ and $\beta$, to produce an output $Y$ of shape $[M, N]$, such that $Y = \alpha X W + \beta Y$.
These GeMM operations are typically run on massively parallel processors, such as Graphics Processing Units (GPUs) that contain hundreds of Streaming Multiprocessors (SMs).
Optimized GPU-based GeMM libraries~\cite{cublas,cublaslt,cutlass} execute the \emph{schoolbook algorithm} that computes $M\times N$ elements of $Y$, where each $Y$ element is a serial summation over the $K$-dimension.
However, sometimes the parallelism provided by the outer $M$ and $N$ dimensions is not enough to fully utilize all SMs of the GPU.
Thus, existing GPU libraries increase the parallelism by splitting the serial reduction over the $K$-dimension.
This scenario is prevalent during LLM serving, where the $M$ dimension refers to the batch size of requests being processed by the LLM.
Hence, when the batch size is large, the GPU kernels perform serial reduction, but when the batch size is small, the reduction is split to improve parallelism.
However, the outputs of serial and split reductions are different because floating-point additions are not associative, i.e., for three floating-point numbers $a$, $b$, and $c$: $a + (b + c) \neq (a + b) + c$.
Therefore, the output for a prompt can change with the number of prompts it is batched with in an LLM inference engine.
Hence, this problem, which we call \emph{batch variance}, is introduced by these parallel reduction optimizations.

Figure~\ref{fig:intro:example} shows an example of batch variance in vLLM~\cite{vllm}, which is a widely used open-source LLM inference serving system.
Since a large batch size provides high parallelism, a no-split, i.e., serial, reduction GeMM kernel is run on all SMs.
In contrast, the split reduction GeMM kernel, used for small batch sizes, divides the reduction across both SMs and then invokes another reduction kernel to combine these results.
Therefore, the large- and small-batch scenarios produce different results.
This inconsistency is not limited to GeMM but is also prevalent in Attention libraries~\cite{flashattention3}, which split the reduction across SMs, and AllReduce libraries~\cite{mscclpp}, which split the reduction across GPUs.

We use \emph{batch invariance} to refer to the property of an LLM serving engine that returns bitwise-identical floating-point outputs irrespective of the batch size for fixed LLM settings, like temperature and the distribution strategy across GPUs.
State-of-the-art batch-invariant engines, such as vLLM's batch-invariant mode (vLLM-BI~\cite{vllmbi}) and LLM-42~\cite{llm422026}, ensure this batch invariance but at the cost of significant performance loss.
Figure~\ref{fig:intro:eval} shows that vLLM-BI and LLM-42 reduce throughput relative to the default batch-variant vLLM by up to 6$\times$.
This overhead relative to vLLM arises because (a) vLLM-BI fixes a single kernel for all cases, for example, a non-split reduction kernel for all batch sizes, thus giving subpar performance at small batch sizes, and (b) LLM-42 relies on system-level verification or correction for every generated token.


In this paper, we present \sysname{}\footnote{\sysname{}, written as \raisebox{-0.4ex}{\includegraphics[height=2.5ex]{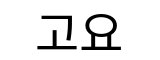}} in Korean, means calm and quiet. This is a reference to ``calming'' the small bitwise mismatches that can lead to large mismatches in the end.},
Our key insight is that the reduction order of a smaller batch with a higher split count can be efficiently emulated by a kernel for a larger batch with a lower split count.
For example, Figure~\ref{fig:intro:example} shows that \sysname{}'s large-batch non-split kernel emulates a split count of 2 to get the same result as the small-batch kernel with a split count of 2 while also utilizing the high parallelism.
Similarly, for Attention and AllReduce, the higher reduction-split value of smaller batch sizes can be efficiently used by kernels for larger batch sizes.
However, it is challenging to achieve this efficiency because (i) the split value varies widely across batch sizes, and (ii) using a split reduction for large batch sizes incurs significant overhead because it requires a separate reduction kernel to reduce the partial outputs.
Therefore, \sysname{} runs in two phases: an offline reduction-split value profiling phase that finds the maximum reduction-split value and an online inference phase that runs efficient kernels using this maximum reduction-split value.
Our GeMM and Attention kernels emulate the maximum reduction-split value by effectively using the GPU's memory hierarchy, where reduced tiles can be distributed across global memory and fast memory, like shared memory and registers.
Moreover, we describe a new AllReduce algorithm that performs reduction over columns of a 2-D input matrix instead of flattening the array, as flattening leads to different outputs within a batch.


\sysname{} extends vLLM~\cite{vllm} with batch-invariant kernels built atop CUTLASS~\cite{cutlass}, DeepGEMM~\cite{deepgemm}, FlashAttention-3~\cite{flashattention3}, and MSCCL++~\cite{mscclpp}.
We evaluate \sysname{} on dense Qwen3-32B and MoE Qwen3-30B-A3B~\cite{qwen3} in \texttt{bf16} and \texttt{fp8} on NVIDIA H200 GPUs.
The maximum overhead of \sysname{}'s batch-invariant GeMM kernel is 1.12$\times$, that of its Attention kernel is 1.26$\times$, and that of its AllReduce kernel is 1.05$\times$.
Additionally, \sysname{} produces identical token sequences across batch sizes and positions while retaining at least 94\% of vLLM's prefill throughput and 89\% of its decode throughput, substantially outperforming existing batch-invariant baselines and closely tracking vLLM's online serving SLO attainment.
Finally, \sysname{} benefits \texttt{fp8} RL post-training by eliminating numerical mismatches between rollout and training, maintaining post-training quality similar to that of \texttt{bf16} while training 3\% faster.

\section{Background}


\subsection{Large Language Models}
A large language model (LLM) is made of many blocks~\cite{attention-is-all-you-need}, where each block is made of several linear layers, non-linear activations, attention, and normalization.
The LLM defines a hidden dimension, which is the size of the token vector processed by the LLM.
Each linear layer is a GeMM operation that multiplies the \emph{input activation} (X) by its \emph{weights} (W) to give the \emph{output activation} (Y).
A \emph{multi-layer perceptron} (MLP) block contains two linear layers and a non-linearity between them.
A \emph{mixture-of-experts} (MoE) block contains several smaller MLP experts that each process only some of the tokens and a linear-layer token router that distributes tokens to experts.
The attention block has three layers: (i) a linear layer to project input activations to Queries (Q), Keys (K), and Values (V), (ii) the core self-attention mechanism, and (iii) a linear layer to project the output of self-attention to the output activation.
The \emph{self-attention} mechanism computes $\operatorname{softmax}(QK^\top/\sqrt{d})V$.
Additionally, within a block, there is an RMSNorm~\cite{rmsnorm} operation that normalizes activations along their hidden dimension.
These operations are highly parallel and thus well suited to efficient execution on Graphics Processing Units (GPUs).

An LLM inference call processes $B\times S$ tokens, where $B$ is the number of requests per batch and $S$ is the number of tokens per request.
During inference, the \emph{prefill} phase processes all inputs, i.e., $S\geq 1$, and the \emph{decode} phase generates tokens serially, i.e., $S=1$.
Thus, for each layer, $X$ and $Y$ have $B\times S$ rows, one per token.
An LLM contains a KV cache per layer that stores keys and values for all previously processed and generated tokens.
To fit model weights and KV caches in memory and reduce latency, LLMs can be divided across multiple GPUs using distribution strategies that invoke collective communication across GPUs.
We focus on two strategies: \emph{tensor parallelism} (TP), which divides weights across GPUs and aggregates partial outputs by AllReduce, and \emph{expert parallelism} (EP), which distributes experts across GPUs and communicates tokens or partial expert outputs via AllToAll or AllReduce.

\subsection{NVIDIA GPU Architecture}
A CUDA kernel is a function executed by many threads under the Single Instruction Multiple Threads (SIMT) paradigm.
These threads run on Streaming Multiprocessors (SMs) of an NVIDIA GPU and access high-bandwidth global memory.
Threads are organized as a 3-dimensional grid of equal-sized thread-blocks, each assigned to an SM.
An SM provides thread-blocks with CUDA cores, private low-latency shared memory, registers, and tensor cores for \texttt{fp64}, \texttt{bf16}, \texttt{fp8}, and other datatypes.
Operations in an LLM are parallelized by dividing the computation into tiles, which are fixed-size blocks of data, and assigning one or more thread-blocks to compute each tile across SMs.

\section{Sources of Batch Variance in LLMs}

State-of-the-art GPU libraries provide multiple kernel implementations for the same operation and select among them dynamically based on the input problem size, which depends on the request batch size.
Because these kernels parallelize reductions differently, they can follow different floating-point summation orders and produce different outputs due to the non-associativity of floating-point addition.
This numerical discrepancy arises in standard serving formats such as \texttt{bf16} and becomes even more pronounced in lower-precision quantized formats such as \texttt{fp8} compared with \texttt{fp32}.
Below, we examine the LLM operations whose outputs vary with batch size or a token's position within a batch.

\spara{Generalized Matrix Multiplication}
A GeMM operation takes two input matrices $X$ of shape $[B\times S, K]$ and $W$ of shape $[K, N]$, with scalars $\alpha$ and $\beta$, and produces an output $Y$ of shape $[B\times S, N]$ such that $Y = \alpha X W + \beta Y$.
Thus, the number of rows, i.e., $M$, of $X$ and $Y$ is $B\times S$.
Existing GeMM kernels~\cite{cutlass, cublas} partition the computation into tiles of fixed size $T_M \times T_N$ and assign a thread-block to compute each tile.
Thus, the outermost loops over the $M$ and $N$ dimensions are run in parallel, and there are $\frac{M}{T_M} \times \frac{N}{T_N}$ thread-blocks.
A tile is computed by summing the products of X's sub-matrix of size $T_M \times K$ and W's sub-matrix of size $K\times T_N$.
Thus, the summation of products should be done serially over the $K$-dimension.

Since the number of rows, i.e., $M = B\times S$, varies during inference, the amount of parallelism depends on the batch size.
Large batch sizes have enough parallelism to use all SMs of a GPU.
Thus, GeMM kernels perform a serial reduction over the $K$-dimension.
But for smaller batch sizes, there is not enough parallelism.
Thus, GeMM kernels split the reduction over $K$ across two or more thread-blocks.
This approach is commonly known as \emph{Split-K}.
We refer to the number of splits as the \emph{reduction-split} value, which varies during runtime, as shown in Table~\ref{tab:bg-splits}.
Thus, setting a reduction-split changes the reduction order from serial to a tree order.
Figure~\ref{fig:intro:example} shows the difference in reduction order for batch sizes of 1 and 64 for a GeMM.
Moreover, Figure~\ref{fig:intro:example} shows that setting a reduction-split requires a separate reduction kernel that can have significant overhead for large batch sizes.
Thus, the first reason for batch variance is the use of different reduction-splits for GeMM.

\begin{table}[t]
\centering
\small
\setlength{\tabcolsep}{4pt}
\resizebox{\columnwidth}{!}{%
\begin{tabular}{@{}ccccc@{}}
\toprule
\textbf{Kernel} & & \textbf{Shape} & \textbf{Split Range} \\
\midrule
{\textbf{GeMM}} & QKV-Proj. & $N=2560,\ K=5120$ & 1--3 \\
\cmidrule(lr){1-4}

\multirow{4}{*}{\makecell[c]{\textbf{Attention}\\ \#(Q/KV Heads)=16/2\\ $d=128$}} & \multirow{4}{*}{KV Length } & 1024 & 1--7 \\
 & & 2048 & 1--14 \\
 & & 4096 & 1--28 \\
 & & 8192 & 1--32 \\
\bottomrule
\end{tabular}%
}
\caption{Split value ranges for GeMM and Attention kernels for \texttt{bf16} Qwen3-32B with TP4 on NVIDIA H200 GPUs.}
\label{tab:bg-splits}
\end{table}

\begin{figure}[t]
    \centering
    \includegraphics[width=\columnwidth]{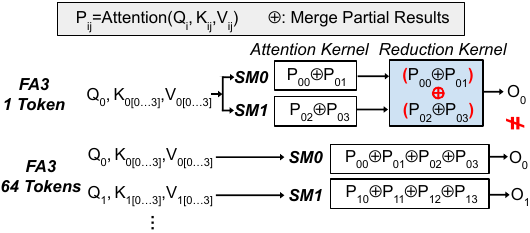}
    \vspace{-5mm}
    \caption{Attention kernels apply reduction-splits for a small batch size (1) and no split for a large batch size (64), leading to different outputs $O_0$ for the same inputs.}
    \label{fig:attention-bg}
\end{figure}

\spara{Attention} 
An attention operation computes $\operatorname{softmax}(QK^\top/\sqrt{d})V$, where $Q$ has shape $[B\times S, d]$, $K$ and $V$ have shape $[L_{kv}, d]$ per request, $d$ is the head dimension, $S$ is the number of query tokens, and $L_{kv}$ is the number of KV tokens.
Similar to GeMM kernels, efficient Attention kernels~\cite{flashattention3} also apply 2-D tiling over the batch and query length.
Since the online-softmax~\cite{rabe2021self} algorithm requires calculating the maximum of each row of $QK^\top$, attention kernels maintain the running maximum value and normalization factor for tiled computations.
Computing $QK^\top$ involves reducing over $d$, and multiplying with $V$ involves reducing over the KV length.
Since the KV length is greater than $d$, the reduction-split is applied over the KV length to increase parallelism for small batch sizes.
Thus, the reduction orders for small and large batch sizes are different.
Figure~\ref{fig:attention-bg} shows an example of different reduction outputs due to reduction-splits.
Table~\ref{tab:bg-splits} shows different reduction-splits for several KV cache lengths.
Moreover, similar to GeMM, setting a reduction-split for a large batch size would lead to significant overhead because of the separate reduction kernel. 
Thus, the second reason for batch variance is the use of reduction splits in Attention kernels.

\begin{figure}[t]
    \centering
    \includegraphics[width=\columnwidth]{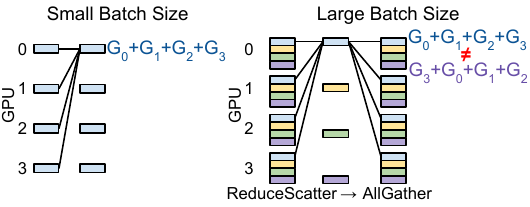}
    \vspace{-5mm}
    \caption{AllReduce uses a 1-Phase algorithm with no reduction-split for small batch sizes and a 2-Phase algorithm that splits the reduction across GPUs for large batch sizes.}
    \label{fig:allreduce-bg}
\end{figure}

\spara{AllReduce} In a distributed multi-GPU system, an AllReduce operation computes the element-wise reduction (e.g., sum) of input arrays across all GPUs so that every GPU receives the final reduced result.
In tensor parallelism, the input is the activation $X$ of shape $[B\times S, H]$.
State-of-the-art GPU communication libraries~\cite{nccl,mscclpp} flatten the 2-D array of tokens into a 1-D array and perform element-wise summation.
Unlike GeMM and Attention, efficient AllReduce libraries use 2-Phase AllReduce for large batch sizes, which splits the reduction across all GPUs, and 1-Phase AllReduce for small batch sizes, which does not split the reduction.
Furthermore, the 2-Phase AllReduce algorithm divides the flattened array into equally sized chunks on all GPUs, such that each GPU handles the reduction of its chunk of the array.
Thus, a token can have different reduction orders based on its position in the flattened array.
Figure~\ref{fig:allreduce-bg} shows the difference in reduction between the two algorithms and the different reduction orders for parts of a flattened array.
Thus, the third reason for batch variance is the use of reduction-splits and different reduction orders within a batch in AllReduce.

\spara{Other Sources} There are other sources of batch variance: (i) normalization kernels like RMSNorm~\cite{rmsnorm} that normalize each token of input $X$ of shape $[B\times S, H]$ by summing all elements of a token vector, (ii) top-$k$/top-$p$ kernels using different tie-breaking methods based on batch sizes, and (iii) shared random number streams across batched requests during sampling.
Since these operations account for only a small fraction of end-to-end inference time compared to GeMM, Attention, and AllReduce, we focus our optimizations on computation and communication kernels while enforcing fixed, batch-independent configurations for these remaining operations (Section~\ref{sec:design:other}).

\section{\sysname{} and its Kernels}
\label{sec:design}
We now define the batch invariance property and present \sysname{} with its efficient batch-invariant kernels.

We define \emph{batch invariance} as a property of an operation such that all kernels for this operation, irrespective of the batch dimension, always produce bitwise-identical outputs for the same inputs.
Consequently, we can also define \emph{batch invariance} as a property of an LLM inference system where, for a given LLM and deployment configuration (e.g., GPU hardware, numerical precision, and distribution), the same input prompt always produces bitwise-identical outputs regardless of this input's batch size.
Moreover, we define \emph{batch-invariant} kernels as kernels that implement the same operation and return bitwise-identical outputs for the same inputs irrespective of the batch dimension.
In this paper, we present \sysname{}, an LLM inference system that ensures batch invariance.
Since LLM inference is a sequence of operations, \sysname{} ensures batch invariance by using its batch-invariant kernels that follow the same reduction-split for all batch sizes.

Since batch sizes can vary significantly during inference, kernels for an operation are invoked with various reduction-split values.
Thus, ensuring low-overhead batch invariance requires choosing a reduction-split that provides minimum overhead across all kernels.
\sysname{}'s key insight is that a kernel with a lower reduction-split value can efficiently emulate a higher reduction-split value.
For example, the QKV GeMM in Qwen3-32B can have reduction-split values ranging from 1 for large batch sizes to 3 for small batch sizes.
Since a small-batch kernel does not have high parallelism, it needs a split value of 3 to obtain maximum performance.
Fortunately, since the large-batch kernel runs with no split, its large $K$-summation dimension allows our kernels to emulate a split value of 3 by overlapping the summation of partially reduced tiles with the computation of the next partially reduced tile.
Therefore, \sysname{} has an offline phase that finds the maximum reduction-split from small batch sizes that can arise during inference, which depends on the sizes of workload requests but is never less than 1.
Then, \sysname{}'s kernels efficiently emulate this reduction-split for all batch sizes.
However, designing kernels to efficiently emulate a reduction-split is challenging for three reasons.
First, the number of thread-blocks for parallel reduction varies with batch size. 
Thus, an incompatibility arises when the maximum reduction-split has to be emulated on fewer thread-blocks.
Second, existing libraries like cuBLASLt~\cite{cublas} allow a reduction-split value to be specified for large batch sizes, but they incur high overhead due to the separate reduction kernel.
Third, the 2-Phase AllReduce algorithm for large batch sizes does not ensure the same reduction order for all tokens in a batch.

The following sections describe our batch-invariant GeMM, Attention, AllReduce, and other reduction kernels that solve these challenges.
We use the following notation in the rest of the paper:
\begin{itemize}
    \item $K$ represents the reduction dimension for all operations.
    \item $S_K$ is the maximum number of reduction-splits used by small batch sizes. In other words, this is the maximum split-K value for all batch sizes.
    \item $T_K$ is the number of parallel thread-blocks or GPUs used to parallelize the reduction. In other words, this is the split-K value for the current batch size. Thus, $T_K \leq S_K$.
\end{itemize}

\subsection{Batch-Invariant GeMM}
\label{sec:gemm}

\begin{algorithm}[t]
    \small
\caption{\small Emulate $S_K$ splits on $T_K$ thread-blocks in GeMM}
\label{alg:gemm-emulation}
\begin{algorithmic}[1]
\Statex $P$: $T_K$ global-memory tile buffers for each $t$. 
\For{\textbf{par} $b=0,\ldots,T_K-1$} \Comment{GeMM Kernel for tile} \label{line:algo:gemm-emulation:loop}
    \State $S_0 \gets S_K-T_K+1$
    \State $(\ell,u) \gets (S_0+b-1,S_0+b)$
    \State \textbf{if} $b=0$ \textbf{then} $\ell \gets 0$
    \For{split $s=\ell,\ldots,u-1$} \label{line:algo:gemm-emulation:split-loop:begin}
        \State $\textit{acc} \gets 0$ \label{line:algo:gemm-emulation:reset-accum}
            \Comment{Reset accumulator for partial tile}
        \For{$k=s \frac{K}{S_K},\ldots,(s+1) \frac{K}{S_K} - 1$} 
            \State $\textit{acc} \gets acc +
                \Call{TensorCore-MMA}{X_{t,k},W_{k,t}}$ \label{line:algo:gemm-emulation:k-loop}
        \EndFor
        \If{$s=0~\textbf{or}~b > 0$} \label{line:algo:gemm-emulation:if}
            \State $P_b \gets \textit{acc}$
        \ElsIf{$b=0$}
            \State $P_0 \gets P_0 + \textit{acc}$
        \EndIf\label{line:algo:gemm-emulation:end-if}
    \EndFor\label{line:algo:gemm-emulation:split-loop:end}
    \If{$T_K=1$}
        \State $Y_t \gets P_0$ \label{line:algo:gemm-emulation:if-write}
    \EndIf
\EndFor
\If{$T_K>1$} \Comment{Subsequent reduction kernel} \label{line:algo:gemm-emulation:separate-reduction}
    \State $\textit{sum} \gets P_0$
    \For{$b=1,\ldots,T_K-1$}
        \State $\textit{sum} \gets \textit{sum} + P_b$
    \EndFor
    \State $Y_t \gets \textit{sum}$
\EndIf
\end{algorithmic}
\end{algorithm}

Existing libraries~\cite{cublaslt, cutlass} store each of the partially reduced tiles in global memory and then have a separate reduction kernel to do the final reduction across partial tiles.
Our GeMM kernels follow the same methodology but also apply several optimizations to reduce the overhead of global memory accesses.
While $S_K$ is the maximum reduction-split value and is fixed across all kernels, $T_K$ depends on the batch size and can range from 1 to $S_K$.
Therefore, the GeMM kernel needs to distribute the split reductions across all $T_K$ thread-blocks and also reduce the global memory accesses for the separate reduction kernel.
The GeMM kernel reduces the number of these global memory reads and writes from $S_K$ per tile to $T_K$ per tile by assigning the first thread-block to reduce $S_K - T_K + 1$ splits while the other thread-blocks write $T_K-1$ partially reduced tiles.

\spara{$S_K$ and $T_K$ Selection}
Our GeMM kernels select $S_K$ for each GeMM operation in an offline phase using NVIDIA cuBLAS~\cite{cublas}, which automatically selects a split count for a given GeMM shape.
This phase calls cuBLAS kernels across row counts $M$ in increments of 1 until its selected split count reaches 1 (at most $M = 2048$ in our experience), and sets $S_K$ to the maximum split count observed.
For each $M$, we set $T_K$ to 1 when cuBLAS does not use splits. 
For row counts where cuBLAS selects splits ($>1$), we profile candidate $1 < T_K \le S_K$ values on our GeMM kernel and record the fastest $T_K$ for each row count to use during inference.
Since $S_K \le 5$ across our evaluated models, the candidate search space and offline profiling overhead remain small.
Note that this small $S_K$ bound also keeps load imbalance between the first thread-block ($S_K - T_K + 1$ splits) and the remaining thread-blocks (one split each) minimal when $T_K > 1$.

\spara{Reduction-Split Emulation Algorithm}
Algorithm~\ref{alg:gemm-emulation} is the GeMM kernel that emulates the maximum reduction split $S_K$ on $T_K$ thread-blocks for a GeMM tile.
The algorithm contains two phases: first, it computes partially reduced tiles for $T_K$ thread-blocks, and then it reduces these $T_K$ partial tiles in a separate kernel.
The first phase works as follows and uses an intermediate tile buffer in global memory to store $T_K$ partially reduced tiles.
This buffer is allocated once by the CPU and is then reused across different GeMM invocations.
First, line~\ref{line:algo:gemm-emulation:loop} launches all $T_K$ parallel thread-blocks, assigning $S_K - T_K + 1$ splits to the first thread-block and determining the range of splits for each thread-block.
For each thread-block, lines~\ref{line:algo:gemm-emulation:split-loop:begin}--\ref{line:algo:gemm-emulation:split-loop:end} compute partially reduced tiles and reduce all partial tiles of the first thread-block.
To compute a partial tile, lines~\ref{line:algo:gemm-emulation:reset-accum}--\ref{line:algo:gemm-emulation:k-loop} initialize the accumulator to zero, loop over the $K$-dimension, multiply the input matrix tiles, and add the products to the accumulator.
When the accumulator, i.e., the partial tile, is computed, lines~\ref{line:algo:gemm-emulation:if}--\ref{line:algo:gemm-emulation:end-if} either store it in the tile buffer or reduce it with the first thread-block's partial tile.
If there is only one thread-block, then the first thread-block has computed the full tile and line~\ref{line:algo:gemm-emulation:if-write} writes this tile to the output. 
Otherwise, line~\ref{line:algo:gemm-emulation:separate-reduction} invokes the subsequent reduction kernel that reduces all partial tiles to compute the final tile.

\begin{figure}
    \centering
    \includegraphics[width=\columnwidth]{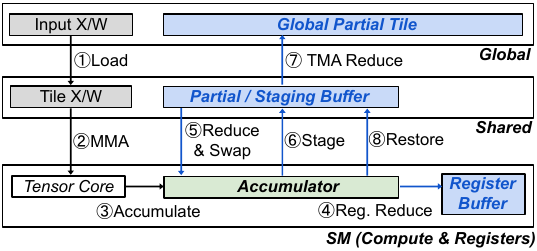}
    \vspace{-5mm}
    \caption{Batch-invariant GeMM pipeline for each tile.}
    \label{fig:matmul}
\end{figure}
\spara{Optimized Emulation}
Our batch-invariant GeMM kernels based on NVIDIA CUTLASS~\cite{cutlass} and DeepGEMM~\cite{deepgemm} implement this algorithm efficiently by optimizing the reductions of the first thread-block.
The key idea of this optimization is that a partially reduced tile can be distributed across shared memory, registers, and global memory, and the reduction of a tile in global memory can be accelerated using the in-memory addition support of NVIDIA's Hopper and later GPU architectures.
Figure~\ref{fig:matmul} shows the workflow of our kernels.
As in existing GeMM kernels, steps \textcircled{1}--\textcircled{3} load tiles of inputs $X$ and $W$ into shared memory asynchronously, perform matrix multiply-accumulate operations using Tensor Cores, and accumulate the output tile in registers.
A partially reduced tile can be stored in registers and shared memory, or also spilled to global memory as highlighted with blue boxes and arrows.
Step \textcircled{4} directly reduces the register-resident portion of the partial tile.
For the portion spilled to global memory, we use Tensor Memory Accelerator (TMA) instructions to perform in-memory additions, thereby avoiding the pipeline of global memory loads, adds, and stores.
Since TMA instructions need a shared-memory staging buffer, we reuse the shared-memory partial tile buffer for staging rather than disturbing the asynchronous input tile loads for the next split  (\textcircled{1}). 
Specifically, we reduce the shared-memory partial tile with its corresponding accumulator registers and swap it into those accumulators (\textcircled{5}), freeing the shared-memory buffer to stage the global-spilled accumulator values for the TMA operation (\textcircled{6}--\textcircled{7}).
Finally, step \textcircled{8} restores the shared-memory partial tile from the accumulators before zeroing out the accumulator registers to resume MMA execution for the next reduction split.


Hence, \sysname{}'s GeMM kernel enables low-overhead batch invariance.

\subsection{Batch-Invariant Attention}
Attention is more complex than GeMM because of the softmax of $QK^\top$ and its multiplication with $V$.
For each query's score row $x$ of length $L_{kv}$ in $QK^\top/\sqrt{d}$, softmax computes:
\[
    \operatorname{softmax}(x)_{j} = \frac{e^{x_{j} - m}}{\sum_{k=1}^{L_{kv}} e^{x_{k} - m}},
    \quad m = \max_{1\leq k\leq L_{kv}} x_{k}.
\]
Current attention libraries, like FlashAttention~\cite{flashattention3}, fuse the whole computation and use an online-softmax~\cite{rabe2021self, flashattention} algorithm that requires tracking the maximum and the normalization denominator.
As in GeMM, when $T_K > 1$, FlashAttention kernels write all partial results to global memory, and a separate reduction kernel reduces these partial results to give the final output.
A partial tile includes partial output tile of $V$ ($U$), row maximum ($m$), and normalization factor ($\ell$).
Moreover, during inference, FlashAttention selects various values of $T_K$ to provide high parallelism while reducing the cost of the separate reduction kernel.
However, Table~\ref{tab:bg-splits} shows that, unlike in GeMM, $S_K$ can be very high, leading to a short length for each KV reduction split.
Thus, our Attention kernel assigns $S_K$ smaller reductions equally across all $T_K$ thread-blocks and optimizes reductions of the first thread-block.
We now present our reduction-split emulation algorithm that emulates $S_K$ splits over $T_K$ parallel Attention thread-blocks.

\spara{$S_K$ and $T_K$ Selection}
During the offline phase, $S_K$ is determined for various KV lengths (1 to 16384 in multiples of 8) and batch sizes in increments of 1.
This phase uses FlashAttention to select $T_K$ for each KV length and all batch sizes, until $T_K$ reaches 1.
Thus, $S_K$ is the maximum value of $T_K$ for a KV length.
For unseen KV lengths, we use FlashAttention's $T_K$ selector function to set $S_K$ to the maximum $T_K$ (i.e., at batch size 1).
Then, we use the same selector to obtain $T_K$ for the current batch size.


\begin{algorithm}[t]
    \small
\caption{\small Emulate $S_K$ splits on $T_K$ thread-blocks in Attention}
\label{alg:attention-emulation}
\begin{algorithmic}[1]
\Statex $P$: $S_K-\lceil S_K/T_K\rceil+1$ partial-tile states $(m,\ell,U)$
\Statex $L_i$: number of KV-blocks for $Q_i$.

\Function{Normalize}{$P$} \Comment{Normalize a partial tile}
    \State $(m,\ell,U) \gets P$
    \State \Return $U/\ell$
\EndFunction

\Function{Merge}{$A,B$} \Comment{Merge two partial tiles}
    \State $(m_a,\ell_a,U_a) \gets A$; $(m_b,\ell_b,U_b) \gets B$
    \State $m \gets \max(m_a,m_b)$
    \State $(\alpha,\beta) \gets (e^{m_a-m},e^{m_b-m})$
    \State $\ell \gets \alpha\ell_a+\beta\ell_b$
    \State $U \gets \alpha U_a+\beta U_b$
    \State \Return $(m,\ell,U)$
\EndFunction

\For{\textbf{par} $b=0,\ldots,T_K-1$} \Comment{Attention kernel for $Q_i$} \label{line:attention-kernel}
    \State $S_0 \gets \lceil S_K/T_K\rceil$ \label{line:attention-kernel:split0}
    \State $(s_\ell,s_u) \gets (\lceil bS_K/T_K\rceil,\lceil(b+1)S_K/T_K\rceil)$ \label{line:attention-kernel:split-range}
    \For{split $s=s_\ell,\ldots,s_u-1$} \label{line:attention-kernel:loop}
        \State $\textit{acc} \gets (-\infty,0,\mathbf{0})$ \Comment{Maximum, normalizer, partial tile} \label{line:attention-kernel:accum}
        \For{$k=\lfloor s\frac{L_i}{S_K}\rfloor,\ldots,\lfloor(s+1)\frac{L_i}{S_K}\rfloor-1$}
            \State $\textit{acc} \gets \Call{FlashAttention}{\textit{acc},Q_i,K_k,V_k}$ \label{line:attention-kernel:loop-over-k}
        \EndFor
        \If{$s=0$} \label{line:attention-kernel:if-store}
            \State $P_0 \gets \textit{acc}$
        \ElsIf{$b=0$}
            \State $P_0 \gets \Call{Merge}{P_0,\textit{acc}}$
        \Else
            \State $P_{s-S_0+1} \gets \textit{acc}$
        \EndIf \label{line:attention-kernel:if-store-end}
    \EndFor\label{line:attention-kernel:loop-end}
    \If{$T_K=1$}
        \State $O_i \gets \Call{Normalize}{P_0}$ \label{line:attention-kernel:tk1}
    \EndIf
\EndFor
\If{$T_K>1$} \Comment{Subsequent reduction kernel} \label{line:attention-kernel:reduction-kernel}
    \State $P \gets P_0$
    \For{$s=1,\ldots,S_K-S_0$}
        \State $P \gets \Call{Merge}{P,P_s}$
    \EndFor
    \State $O_i \gets \Call{Normalize}{P}$
\EndIf
\end{algorithmic}
\end{algorithm}

\spara{Reduction-Split Emulation Algorithm} Algorithm~\ref{alg:attention-emulation} emulates $S_K$ splits on $T_K$ thread-blocks for each query head's multiplication with keys and values.
The algorithm needs a global memory buffer that stores the partial tiles for $S_K - \lceil S_K / T_K \rceil + 1$ splits.
This buffer is allocated once and reused across all batch sizes.
The algorithm also defines two helper functions for merging two partial tiles and normalizing a tile.
Line~\ref{line:attention-kernel} starts the emulation kernel for multiplication of $Q$, $K$, and $V$ across all $T_K$ thread-blocks.
Lines~\ref{line:attention-kernel:split0}--\ref{line:attention-kernel:split-range} assign split ranges to all thread-blocks. 
Each block in lines~\ref{line:attention-kernel:loop}--\ref{line:attention-kernel:loop-end} goes through all its splits and computes its partial tiles.
For each split, lines~\ref{line:attention-kernel:accum}--\ref{line:attention-kernel:loop-over-k} initialize the partial tile accumulator to zero, the maximum to negative infinity, and the normalization factor to zero, then update these accumulators for all $KV$-blocks in that split range.
After computing a partial tile, lines~\ref{line:attention-kernel:if-store}--\ref{line:attention-kernel:if-store-end} either store this partial tile or merge it with an existing partial tile for the first thread-block.
Finally, either the final tile is written to memory at line~\ref{line:attention-kernel:tk1} if $T_K=1$, or a subsequent reduction kernel reduces all computed tiles at line~\ref{line:attention-kernel:reduction-kernel}.

\spara{Optimized Emulation} 
Our batch-invariant Attention kernels are based on FlashAttention-3~\cite{flashattention3} and implement this algorithm efficiently by optimizing reductions on the first thread-block.
We found that FlashAttention-3 kernels have a 128$\times$128 tile size with \texttt{fp32} accumulators in our setup (Section~\ref{sec:experimental-setup}), which requires 64KB per tile.
As these kernels have extra shared memory to fit the full partial tile, our kernels store it entirely in shared memory.
However, we store the maximum and normalization in thread-local registers because each thread holds fragments of two rows, so storing these values needs only two registers per thread. 
Thus, our kernels avoid global memory access for the first thread-block's reduction by updating the partial tile in shared memory and registers.

Furthermore, for small decode batches where even assigning one thread-block per split ($T_K = S_K$) leaves SMs underutilized, we use the on-chip distributed shared memory (DSM)~\cite{h100} feature of modern NVIDIA GPUs to parallelize the reduction of partial tiles.
Our kernels group multiple thread-blocks into a cluster to compute attention scores and local statistics across the reduction dimension in parallel.
These thread-blocks then pass the running online-softmax state sequentially through DSM, preserving the exact intra-split reduction order without extra global-memory traffic.

\subsection{Batch-Invariant Communication}
\label{sec:comm}

\sysname{} provides efficient batch-invariant AllReduce kernels for two widely used algorithms in vLLM~\cite{vllm}: 2-Phase AllReduce for larger batch sizes and 1-Phase AllReduce for smaller batch sizes.
While 2-Phase AllReduce sets $S_K$ to the number of GPUs, 1-Phase AllReduce uses $S_K=1$.
Moreover, as Figure~\ref{fig:allreduce-bg} shows, the reduction order differs across tokens in a batch.
Therefore, our AllReduce kernels fix the reduction split and the reduction order across all algorithms.
Below, we describe the batch-invariant AllReduce algorithms and efficient kernels.

\spara{$S_K$ and $T_K$ Selection}
We always set both $S_K$ and $T_K$ to the number of GPUs used for tensor parallelism.

\begin{figure}[t]
    \centering
    \includegraphics[width=\columnwidth]{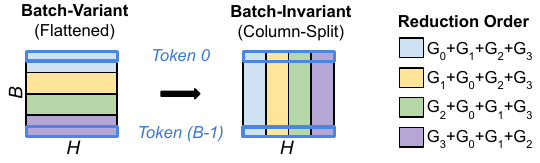}
    \vspace{-5mm}
    \caption{Batch-Variant vs. Batch-Invariant 2-Phase AllReduce on 4 GPUs. Data with the same color is reduced on the same GPU. While the former divides the 1-D flattened input, the latter divides the 2-D input across columns to ensure the same reduction order for each token.}
    \label{fig:allreduce-main}
\end{figure}

\spara{Reduction-Split Emulation Algorithms}
The batch-variant 2-Phase algorithm flattens a 2-D input into a 1-D array and splits the reduction among all $G$ GPUs by dividing the 1-D array into $G$ equally sized chunks, each with a different reduction order.
Figure~\ref{fig:allreduce-main} shows that our batch-invariant 2-Phase algorithm takes the 2-D input and splits the reduction among GPUs along the column dimension so that the same column split has the same reduction order across all tokens.
Therefore, with our batch-invariant 2-Phase algorithm, a token will always have the same reduction order irrespective of its position in the batch.

In the 1-Phase algorithm, all GPUs send their inputs to each other and then reduce them individually.
Thus, in this algorithm, the reduction is not split.
We extend the workflow of 2-Phase AllReduce to 1-Phase AllReduce, i.e., 1-Phase AllReduce also divides each 2-D input into $G$ equally sized chunks across the column dimension and follows the same reduction-split of $G$ as 2-Phase AllReduce.

\spara{Efficient Execution}
State-of-the-art AllReduce kernels~\cite{mscclpp, nccl} flatten a 2-D input array into a 1-D array to ensure coalesced memory accesses across threads.
However, we found that the hidden dimension ($H$) for LLMs is large enough during inference that even after splitting it across $G$ GPUs, kernels should be able to ensure coalesced memory accesses.
Therefore, our 2-Phase and 1-Phase kernels based on MSCCL++~\cite{mscclpp} divide a 2-D input array into 2-D chunks of shape $[\frac{T_M}{H\div G}, \frac{H}{G}]$, where $T_M$ is the chunk size, and communicate these chunks across GPUs.
Moreover, our 1-Phase kernels emulate the reduction split $G$ by reordering the registers to follow the column-wise reduction order before performing the accumulation.
Thus, \sysname{}'s AllReduce kernels ensure batch invariance efficiently.

\subsection{Other Batch-Invariant Kernels}
\label{sec:design:other}
\spara{Normalization} Normalization operations like RMSNorm~\cite{rmsnorm}, BatchNorm~\cite{batchnorm}, and LayerNorm~\cite{layernorm} normalize a 2-D input by summing up all values across a dimension and then dividing each element by this sum along the other dimensions.
Similar to other operations, an efficient normalization kernel changes the reduction order based on the batch size.
Fortunately, these normalization operations account for a very small portion of the overall runtime. 
Thus, we fix the thread-block and reduction split configuration of normalization kernels across batch sizes.

\spara{Top-K/Top-P Filtering and Sampling}
For non-greedy decoding, token sampling can introduce two sources of batch variance even when input logits are bitwise identical.
First, vLLM dispatches different top-$k$/top-$p$ sampler kernels for small and large batches, and these kernels differ in their top-$k$ tie-breaking and top-$p$ cutoff calculation.
Second, batched sampling can draw random numbers from a shared stream, coupling outputs to batch position and co-scheduled requests. 
\sysname{} eliminates both issues by using the large-batch sampler kernel across all batch sizes and using a stateless batched RNG keyed solely on each request's seed and token position.

\spara{Mixture-of-Experts (MoE)}
On each GPU, \sysname{} uses a separate reduction kernel that sums a token's local expert outputs in top-$k$ order, avoiding unordered atomic additions in vLLM.
Moreover, cross-GPU expert reductions use our batch-invariant AllReduce kernels (Section~\ref{sec:comm}), preserving bitwise-identical MoE outputs under a fixed expert placement.

\section{Implementation}
\label{sec:implementation}

We implement \sysname{} in Python, C++, and CUDA on vLLM~v0.24~\cite{vllm} (PyTorch~2.11, CUDA~13.0), selectively replacing operations with batch-variant operations while leaving batch-invariant operations unchanged.
For \texttt{bf16} GeMM, we profile cuBLAS kernel selections via Nsight Systems and extend CUTLASS~v4.5.2~\cite{cutlass} with matching tile and pipeline configurations.
For block-scaled \texttt{fp8} GeMM, since DeepGEMM~v2.8.2~\cite{deepgemm} lacks reduction split support by default, we add multi-block Split-K execution and apply our Split-K emulation to layers where small-batch splitting improves latency.
We extend FlashAttention-3~v3.0.1~\cite{flashattention3} while supporting attention runtime configurations such as prefill, decode, and mixed batches. 
Additionally, we implement our column-split collectives based on MSCCL++~v0.10~\cite{mscclpp}. 
We used AI coding agents to assist with C++/PyTorch operator bindings, vLLM integration, and benchmarking scripts, with all kernel implementations and results verified by the authors.

\section{Evaluation}
\label{sec:evaluation}


\begin{figure*}[t]
    \centering
    \includegraphics[width=\textwidth]{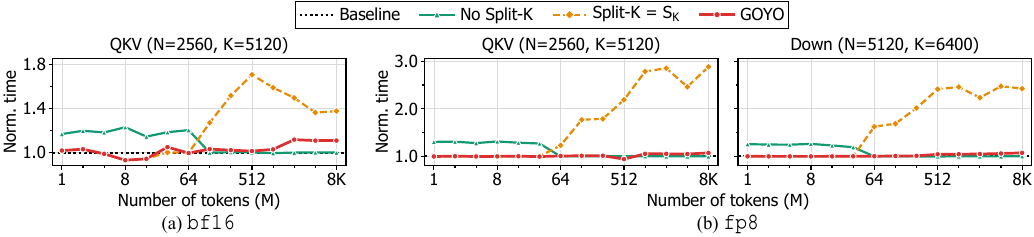}
    \vspace{-5mm}
    \caption{GeMM kernel time normalized to the baseline CUTLASS (\texttt{bf16}) and DeepGEMM (\texttt{fp8}) kernels for operations in Qwen3-32B TP4.}
    \label{fig:eval-matmul}
\end{figure*}

\begin{figure*}[t]
    \centering
    \includegraphics[width=0.97\textwidth]{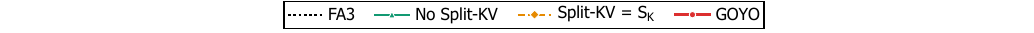}
    \begin{subfigure}[b]{0.355\textwidth}
        \includegraphics[width=\linewidth]{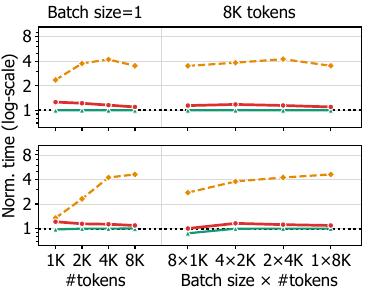}
        \caption{Prefill}
        \label{fig:eval-attention:prefill}
    \end{subfigure}%
    \begin{subfigure}[b]{0.630\textwidth}
        \includegraphics[width=\linewidth]{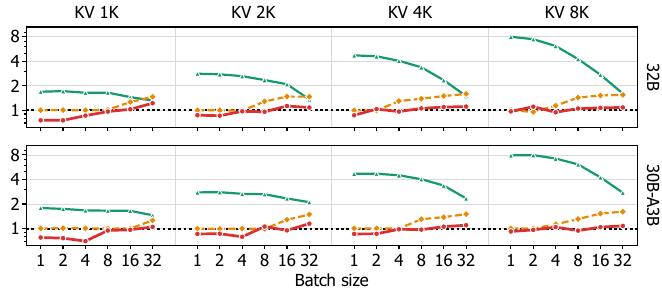}
        \caption{Decode}
        \label{fig:eval-attention:decode}
    \end{subfigure}
    \caption{Runtime of Attention kernels normalized to FlashAttention-3 for prefill and decode with several batch sizes and KV lengths.
    \textit{K} denotes product with 1024.}
    \label{fig:eval-attention}
\end{figure*}

\begin{figure}[t]
    \centering
    \includegraphics[width=\columnwidth]{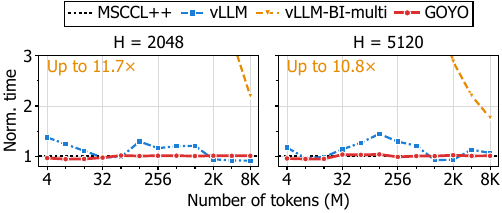}
    \vspace{-5mm}
    \caption{AllReduce kernel time normalized to MSCCL++ for Qwen3-30B-A3B and -32B's hidden sizes ($H$).}
    \label{fig:eval-collective}
\end{figure}

\subsection{Experimental Setup}
\label{sec:experimental-setup}
We run all our experiments on NVIDIA DGX with 8 NVIDIA H200 GPUs connected through NVSwitch, using vLLM v0.24, PyTorch 2.11 with CUDA 13.0 on Ubuntu 24.04.
%
Since a GPU can throttle to a lower frequency, for kernel evaluation, we fix GPUs to a steady-state frequency of 1605\,MHz and report mean of 1000 runs after 100 warmups. 
For end-to-end runs, we reset the frequency to default. 
We evaluate \texttt{bf16}/\texttt{fp8} Qwen3-32B (dense) with TP4 and a Qwen3-30B-A3B (MoE) with TP4/EP4~\cite{qwen3}.
We use greedy decoding, i.e., temperature set to zero, for all experiments other than in Section~\ref{sec:eval:rl}.

\spara{Baselines}
We compare \sysname{} against batch-variant \emph{vLLM}~\cite{vllm} and vLLM with FlashInfer (\emph{vLLM+FI}), and batch-invariant \emph{vLLM-BI}~\cite{vllmbi} and \emph{LLM-42}~\cite{llm422026}.
vLLM-BI is vLLM's built-in batch-invariant mode, which enforces fixed reductions by restricting dynamic kernel configurations.
LLM-42 adds batch invariance to SGLang~\cite{sglang} via a decode--verify--rollback protocol. 
We set LLM-42 to guarantee all input prompts are batch-invariant.

\spara{Workloads and Metrics}
We measure per-GPU prefill and decode throughput on fixed batches of $8$ or $64$ prompts with $1\text{K}$ or $8\text{K}$ inputs ($1$ output token for prefill; $64$ or $128$ for decode, respectively).
We also evaluate end-to-end serving performance on the ShareGPT~\cite{sharegpt} (mean 220 input and 204 output tokens) and arXiv~\cite{arxiv} (mean 8,405 input and 206 output tokens) datasets.
For different request rates, we perform a single 90\,s replay of Poisson arrivals with trace-specified output lengths.
We set service-level objectives (SLOs) on time to first token (TTFT~$\le$~1\,s) and per-request mean time between tokens (TBT~$\le$~50\,ms).
We report SLO attainment across request rates and scaled SLO thresholds under light (lowest tested rate) and heavy load (the lowest tested rate at or above half of vLLM's goodput, the maximum rate meeting both SLOs for 90\% of requests, or half of the highest tested rate where vLLM meets both SLOs at every tested rate)~\cite{distserve}.

\subsection{Kernel Performance}
\label{sec:eval-attention}

\spara{GeMM}
Figure~\ref{fig:eval-matmul} evaluates \sysname{}'s GeMM performance over CUTLASS for \texttt{bf16} and DeepGEMM for \texttt{fp8} on GeMM sizes in Qwen3-32B TP4 that have $S_K > 1$.
\sysname{}'s GeMM normalized time over baselines ranges from 0.93--1.12$\times$ for \texttt{bf16} and 0.94--1.07$\times$ for \texttt{fp8} and tends to increase with batch size.
To show the effectiveness of our kernels, we have two more configurations: \emph{No Split-K} where all kernels have $T_K=S_K=1$ and \emph{Split-K=$S_K$} where all kernels split the reduction on $S_K$ thread-blocks.   
Both configurations have significantly higher normalized runtime of up to 1.70$\times$ for \texttt{bf16} and 2.88$\times$ for \texttt{fp8} over baselines.
This is because \sysname{} retains the best $T_K$ for a batch size and efficiently emulates $S_K$ on these $T_K$ thread-blocks, thereby avoiding the partial tile storage and a separate reduction kernel when $T_K=1$.
Moreover, \sysname{} outperforms CUTLASS by up to 7\% on the QKV projection for $M\leq 16$ because the default heuristic selects $T_K=2$ for $M \le 16$ and $T_K=3$ for $M=32$--$64$ but \sysname{}'s offline tuning found that $T_K = S_K=3$ performs best for $M\leq 16$.

\spara{Attention} Figure~\ref{fig:eval-attention} shows results for evaluating \sysname{}'s Attention kernels against the default FlashAttention-3 for both prefill and decode.
We also compare against two configurations of FlashAttention-3: \emph{No Split-KV}, i.e., $S_K=1$, where no reduction is split, and \emph{Split-KV=$S_K$} where kernels split the reduction on $S_K$ thread-blocks.
Figure~\ref{fig:eval-attention:prefill} shows prefill results where we vary either a single prompt's length or hold total tokens at 8192 while varying the batch size.
\sysname{}'s Attention kernel has normalized runtime of up to 1.26$\times$ over FlashAttention-3 while the Split-KV version has overhead of up to 4.61$\times$.
Thus, \sysname{}'s reduction using shared memory and registers provides significant improvement.
However, since prefill cases provide enough parallelism, the No Split-KV version matches the baseline with no overhead.

Figure~\ref{fig:eval-attention:decode} shows decode results for different batch sizes and KV lengths.
\sysname{}'s Attention kernel has 0.70--1.22$\times$ normalized time on both LLMs.
For batches up to four, \sysname{} is up to 30\% faster by using distributed shared memory to allow multiple thread-blocks to compute a single split.
However, No Split-KV leaves GPU resources underutilized, increasing latency by up to 7.96$\times$, while Split-KV = $S_K$ is up to 1.61$\times$ slower than the baseline due to unnecessary splitting.

\spara{AllReduce}
Figure~\ref{fig:eval-collective} shows results for evaluation of AllReduce for hidden sizes of Qwen3-30B-A3B and Qwen3-32B.
We compare against batch-variant vLLM and MSCCL++, both of which implement 1-Phase and 2-Phase AllReduce for different batch sizes.
We also include \emph{vLLM-BI-multi}, which uses NVIDIA NCCL's~\cite{nccl} batch-invariant protocols to fix tree-reduction order. 
\sysname{}'s AllReduce closely matches MSCCL++ on various batch sizes within 5.5\% overhead and is faster than vLLM on most of the measured input sizes, while vLLM-BI-multi has an overhead of 1.77--11.7$\times$ over MSCCL++.
Thus, \sysname{}'s AllReduce achieves batch invariance with minimal slowdown through both its columnwise-split for 2-Phase algorithm and reduction-split emulation in 1-Phase algorithm. 

\begin{figure}[t]
    \centering
    \includegraphics[width=\columnwidth]{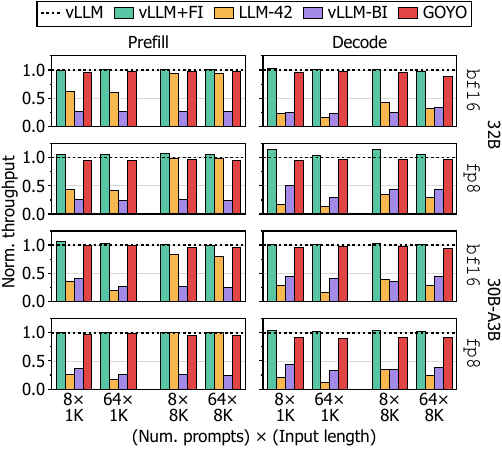}
    \vspace{-5mm}
    \caption{Per-GPU prefill and decode throughput for batch sizes ($8, 64$) and input lengths ($1\text{K}, 8\text{K}$), normalized to vLLM.}
    \label{fig:eval-fixed}
\end{figure}

\begin{figure*}[t]
    \centering
    \includegraphics[width=\textwidth]{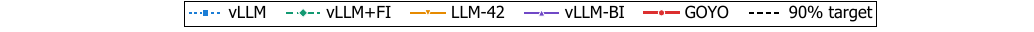}
    \begin{subfigure}[b]{\textwidth}
        \includegraphics[width=\linewidth]{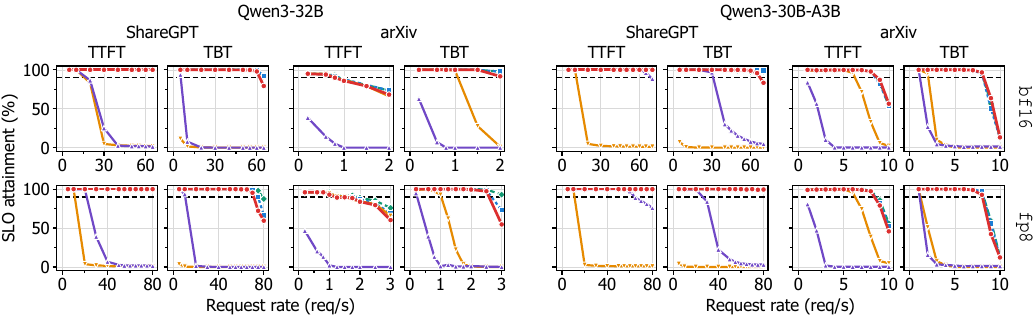}
        \caption{TTFT and TBT SLO attainment across request rates}
        \label{fig:eval-e2e:a}
    \end{subfigure}
    \begin{subfigure}[b]{\textwidth}
        \includegraphics[width=\linewidth]{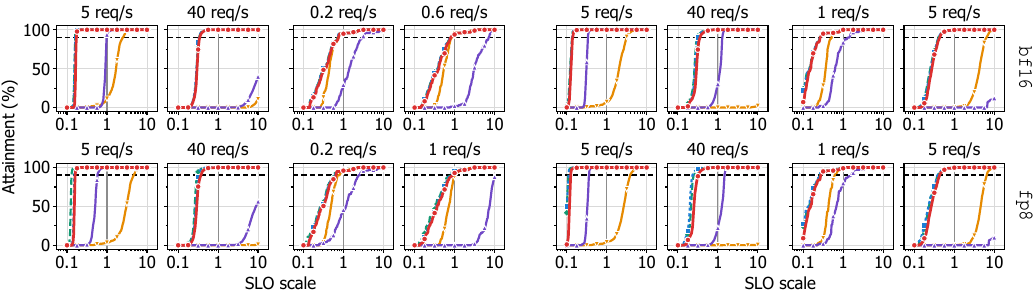}
        \caption{Joint SLO attainment under scaled SLO thresholds}
        \label{fig:eval-e2e:b}
    \end{subfigure}
    \caption{Online serving SLO attainment on ShareGPT and arXiv in \texttt{bf16} and \texttt{fp8}: (a) across request rates for TTFT ($\le$ 1\,s) and TBT ($\le$ 50\,ms), and (b) joint attainment under scaled SLO thresholds.}
    \label{fig:eval-e2e}
\end{figure*}


\subsection{End-to-End Performance}

\spara{Fixed-Size Throughput} Figure~\ref{fig:eval-fixed} shows end-to-end throughput for both prefill and decode across fixed-shape batches on random token prompts.
\sysname{} retains 94--100\% of vLLM's prefill throughput and 89--98\% of vLLM's decode throughput.
Even relative to \emph{vLLM+FI}, which achieves 0.98--1.14$\times$ vLLM's throughput, \sysname{} retains 83--98\% throughput.
However, both current batch-invariant systems are significantly slower than vLLM.
\emph{vLLM-BI} reaches only 23--50\% of vLLM in prefill and decode due to restricted kernel and collective configurations. 
\emph{LLM-42} achieves 80--101\% on $8\text{K}$ prefills but drops to 17--62\% on $1\text{K}$ prefills and 12--42\% in decode, due to its unbatched prefill execution and periodic grouped-verification passes across all requests~\cite{llm422026}.

\spara{Online Serving} Figure~\ref{fig:eval-e2e:a} shows TTFT and TBT SLO attainment across various request rates.
Up to the 90\% SLO threshold, \sysname{} closely tracks vLLM across most configurations: across the tested rates, it sustains 90\% TBT attainment over 95--100\% of vLLM's passing range on ShareGPT, and stays within 3\% of vLLM across all arXiv TBT configurations and Qwen3-30B-A3B arXiv TTFT.
Gaps appear mainly on Qwen3-32B with arXiv, where TTFT trails vLLM by up to 2.2 percentage points before vLLM drops below 90\%, and TBT falls faster past saturation (e.g., 55\% vs.\ 73\% at 3.0\,req/s in \texttt{fp8}).
However, both batch-invariant baselines degrade sharply even at low load.
On ShareGPT, vLLM-BI sustains up to 44\% of vLLM's 90\%-attainment TBT rate, while LLM-42 meets the TBT SLO for up to 11\% of requests.


Figure~\ref{fig:eval-e2e:b} evaluates latency sensitivity by scaling both TTFT and TBT thresholds by a common factor (\emph{SLO scale}).
To reach 90\% joint attainment, \sysname{} requires SLO scales of only 1.02--1.13$\times$ (\texttt{bf16}) and 1.04--1.39$\times$ (\texttt{fp8}) those of vLLM across all panels, remaining close to vLLM even under substantially tighter latency budgets.
In contrast, existing batch-invariant baselines mostly require much looser thresholds.
For example, at 5\,req/s on ShareGPT, vLLM-BI requires 2.5--6.1$\times$ and LLM-42 requires 16--35$\times$ vLLM's 90\%-attainment scale.
Additionally, at 40\,req/s on ShareGPT, LLM-42 never reaches 90\% attainment even at $10\times$ the unscaled SLOs, nor does vLLM-BI on Qwen3-32B.

\begin{figure}[t]
    \centering
    \includegraphics[width=\columnwidth]{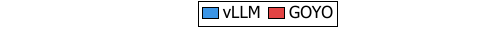}
    \begin{subfigure}[b]{0.5296\columnwidth}
        \includegraphics[width=\linewidth]{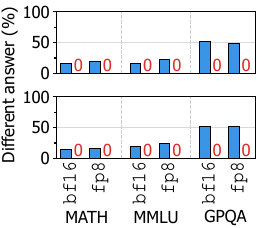}
        \caption{Across batch sizes}
        \label{fig:eval-disagreement:a}
    \end{subfigure}%
    \begin{subfigure}[b]{0.4704\columnwidth}
        \includegraphics[width=\linewidth]{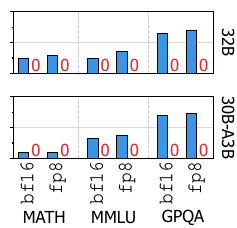}
        \caption{Within a batch of 64}
        \label{fig:eval-disagreement:b}
    \end{subfigure}
    \caption{Percentage of prompts producing different final answers (a) across batch sizes and (b) across positions within a batch of 64 (0\% indicates consistent final answers).
    }
    \label{fig:eval-disagreement}
\end{figure}

\subsection{Batch Invariance Case Study}
\label{sec:eval:batch-invar}
We evaluate how batch variance affects greedy decoding on MATH-500 (\emph{MATH})~\cite{hendrycksmath2021, lightman2024let}, MMLU-Pro (\emph{MMLU})~\cite{mmlu-pro} (512 sampled questions), and GPQA-Diamond (\emph{GPQA})~\cite{gpqa}, where each prompt generates intermediate reasoning tokens before a concrete final answer.
We run two experiments for each prompt: (i) replicate the prompt into a batch size of $\{1,4,16,64\}$ and check if all runs produce the same final answer across batch sizes, and (ii) replicate the prompt in a batch size of 64 and check if all prompts within the batch produce the same final answer.
We report the percentage of prompts producing different final answers in Figure~\ref{fig:eval-disagreement}.

\sysname{} produces identical token sequences, and thus 0\% final-answer disagreement, for all prompts across all batch sizes and batch positions.
In contrast, across batch sizes (Figure~\ref{fig:eval-disagreement:a}), vLLM produces different final answers for 14--53\% of prompts (14--24\% on MATH and MMLU, and 48--53\% on GPQA).
Even within a single batch of 64 identical prompts (Figure~\ref{fig:eval-disagreement:b}), position-dependent reductions of 2-Phase AllReduce cause 10--73\% of prompts to yield different final answers across batch positions, reaching 65--73\% on GPQA.


\subsection{Reinforcement Learning Case Study}
\label{sec:eval:rl}

\begin{figure}[t]
    \centering
    \captionsetup[subfigure]{justification=centering}
    \includegraphics[width=\columnwidth]{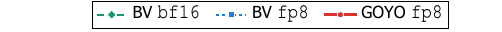}
    \begin{subfigure}[t]{0.3329\columnwidth}
        \includegraphics[width=\linewidth]{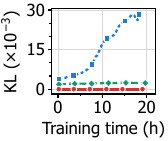}
        \caption{Mismatch KL}
        \label{fig:eval-rl:a}
    \end{subfigure}%
    \begin{subfigure}[t]{0.3286\columnwidth}
        \includegraphics[width=\linewidth]{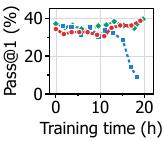}
        \caption{SWE-bench Verified}
        \label{fig:eval-rl:b}
    \end{subfigure}%
    \begin{subfigure}[t]{0.3385\columnwidth}
        \includegraphics[width=\linewidth]{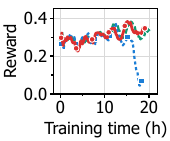}
        \caption{Training reward}
        \label{fig:eval-rl:c}
    \end{subfigure}
    \caption{RL post-training results from one run per configuration. \emph{BV} refers to batch-variant post-training. (a) rollout-training mismatch KL, shown as 10-step trailing means, (b) SWE-bench Verified pass@1, evaluated every 10 steps, and (c) training reward. 
    }
    \label{fig:eval-rl}
\end{figure}

RL post-training refines a pretrained LLM using task rewards by alternating between trajectory generation (\emph{rollouts}) in an inference engine and weight updates in a trainer.
Because the two engines batch tokens differently, batch-variant kernels introduce log-probability mismatches between rollout and training forwards that can destabilize on-policy updates.

To evaluate this effect, we post-train Qwen3-Coder-30B-A3B-Instruct~\cite{qwen3} with TP4 and EP4 for 100 GRPO~\cite{grpo} steps on SWE-smith~\cite{swe-smith}, using a multi-turn coding agent by sampling 16 rollouts for each of 16 tasks per training step at temperature 1.0. 
We verify with SWE-bench Verified~\cite{swe-bench-verified} tasks every 10 steps. 
Using Verl~\cite{verl} as the base, all configurations train \texttt{bf16} parameters with a \texttt{bf16} backward pass.
BV \texttt{fp8} and BV \texttt{bf16} use vLLM \texttt{fp8}/\texttt{bf16} rollouts and Transformer Engine~\cite{transformer-engine} \texttt{fp8}/\texttt{bf16} trainer forwards.
\sysname{} (\texttt{fp8}) uses \sysname{}'s batch-invariant \texttt{fp8} kernels in both, with sequence parallelism disabled to match vLLM's TP layout. 

Figure~\ref{fig:eval-rl} shows that \sysname{} \texttt{fp8} eliminates the measured train-inference mismatch and maintains training quality comparable to BV \texttt{bf16} with minimal overhead, whereas BV \texttt{fp8} degrades late in training.
\sysname{} \texttt{fp8} maintains zero Kullback--Leibler (KL) divergence~\cite{kullback1951information} between the rollout and trainer policies, with bitwise-identical token log-probabilities across all 100 steps (Figure~\ref{fig:eval-rl:a}).
In contrast, BV \texttt{fp8}'s mismatch KL increases to $28.4\times10^{-3}$ in the last 10 steps, while BV \texttt{bf16}'s stays consistent. 
This increasing mismatch is followed by a decline in the verification accuracy. 
On SWE-bench Verified, \sysname{} \texttt{fp8} improves from $34.3\%$ to $38.7\%$, approaching BV \texttt{bf16}'s final $39.5\%$ (Figure~\ref{fig:eval-rl:b}), while BV \texttt{fp8} falls from $34.3\%$ to $8.9\%$ pass@1.
The training reward (Figure~\ref{fig:eval-rl:c}) also follows a similar trend. 
Moreover, \sysname{} \texttt{fp8} runs 100 steps $4.1\%$ longer than BV \texttt{fp8} and $3.1\%$ faster than BV \texttt{bf16}. 
These single-run results suggest that batch-invariant execution can help maintain post-training quality by eliminating numerical mismatch between rollout and training with modest training time overhead.

\section{Related Work}
\label{sec:related-work}

\spara{Kernel-Level Numerical Consistency}
Prior work achieves numerical reproducibility by controlling floating-point computations within individual operators.
He et al.~\cite{thinkingmachines2025} design batch-invariant kernels, including GeMM that avoids Split-K.
DeepSeek-V4~\cite{deepseekv42026} similarly avoids Split-K/-KV in general, introducing additional optimizations to recover performance.
Bai and Shen~\cite{vllmconsistency2026} develop an agent-guided workflow for modifying high-performance inference kernels, but partially fix batch-dependent kernel selections to ensure consistency.
Google's Zero-TIM~\cite{googlezerotim2026} uses fixed-order reductions on TPUs, while RepDL~\cite{repdl2025} implements fully connected and convolution operators with fixed summation orders without targeting low-precision and Split-K optimizations.
In contrast, \sysname{} preserves workload-adaptive GPU kernel configurations, including Split-K/-KV parallelism and communication algorithms, while reproducing the target reduction order.

\spara{System-Level Batch Invariance}
System-level approaches enforce reproducibility by controlling request execution or verifying generated outputs.
vLLM~\cite{vllm} and SGLang~\cite{sglang} provide batch-invariant execution modes that restrict certain workload-dependent kernel configurations. 
CoRun~\cite{corun2026} isolates prefill requests and pads decode batches to a fixed shape, while BlockLock~\cite{blocklock2026} preserves batched prefill but fixes the execution geometry of protected requests.
Vosti~\cite{vosti2026} formally verifies deterministic LLM serving while constraining kernel configurations to remain independent of runtime batch state.
Detent~\cite{detent2026} analyzes kernel-selection logic to identify the minimum set of batch-dependent values to fix, then tunes these values for a target workload before deployment.
LLM-42~\cite{llm422026} instead verifies fast-path decoding through grouped fixed-shape verification, rolling back and recomputing mismatched tokens.
\sysname{}'s kernel-level approach avoids fixed request geometry and separate verification passes while allowing workload-dependent execution configurations.

\spara{Numerical Reproducibility and Verification}
Another line of work addresses reproducibility for verifying computations and ensuring consistency across execution environments.
Yang et al.~\cite{taming2026} reconstruct closed-source GPU arithmetic, enforce reduction orders through compiler transformations, and check bitwise equivalence during autotuning.
Hawkeye~\cite{hawkeye2026} reproduces Tensor Core arithmetic on CPUs, while Verde~\cite{verde2025} develops reproducible operators to verify ML computations delegated to untrusted providers.
Other work achieves order-independent floating-point summation using specialized accumulators~\cite{reproblas2020}, or targets bitwise consistency across tensor-parallel configurations~\cite{tpinvariance2025} and GPU architectures~\cite{crossgpu2026}.
Studies of numerical nondeterminism in LLM inference~\cite{numericalnondeterminism2025} further characterize its impact on evaluation and mitigate numerical variation through higher-precision computation.

\section{Conclusion and Future Work}
\label{sec:conclusion}

We presented \sysname{}, a batch-invariant LLM serving system that fixes floating-point reduction orders while preserving workload-adaptive GPU execution by emulating small-batch reduction-split counts within large-batch kernels.
Evaluated on dense and MoE models in \texttt{bf16} and \texttt{fp8}, \sysname{} produces identical token sequences across batch sizes and positions while retaining at least 89\% of vLLM's inference throughput, closely tracking online serving SLOs and eliminating rollout-trainer numerical mismatch in RL post-training.
Future work includes extending batch-invariant reduction orders across varying tensor- and expert-parallelism degrees, as well as co-designing reduction orders with native kernel pipelines to further reduce intermediate buffering overhead.




\bibliographystyle{plain}
\bibliography{references}

\end{document}